\documentclass[11pt]{article}
\usepackage[margin=1in]{geometry}
\usepackage[T1]{fontenc}
\usepackage[utf8]{inputenc}
\usepackage{lmodern,microtype,amsmath,booktabs,xcolor}
\usepackage[numbers,sort&compress]{natbib}
\usepackage[hidelinks]{hyperref}
\title{Acting on Choices That Do Not Stand\\ \large Small language models, lost decisions, and the price of a check}
\author{Santhosh Kumar Ravindran \\ Microsoft Corporation, Redmond, WA, USA \\ \texttt{santhosh.ravindran@microsoft.com}}
\date{December 2026}
\begin{document}
\maketitle
\begin{abstract}
People tell an assistant to ``send the draft we settled on''. We study what three small open language models, the most willing to ask of nine we screened, do when no such decision stands. In 100 constructed sessions where nothing in view said which of two items had been chosen, they changed one without asking in 88, 52 and 11 sessions, and 88 of these 151 changes hit the wrong item. In a second experiment the user had only been thinking, had leaned towards an item, or had taken a choice back. With the whole conversation in view, the models still acted on 94 of 108 such requests. We then tested a remedy built from known parts: the model lists which choices are settled, and code refuses any action the list does not support. Against written instructions, unasked changes were 3 rather than 83 of 216, but only 133 rather than 210 of 216 real choices were carried out. The list without the check did worse than the instructions. Much of the loss came from one sentence in our own sessions, ``Not yet though, I'll tell you when.'' In a second test, designed after seeing this and run on new sessions without it, unasked changes were 1 rather than 74, and real choices carried out 194 rather than 211. That loss of 7.9 points (95\% interval 3.2 to 13.4) does not meet the criterion we had set in advance, which was to rule out a loss of five points. The paper describes a failure, the cost of one remedy, and how far a single sentence in the test material moved that cost. It does not offer a proven solution.
\end{abstract}

\section{Introduction}
Long work with an assistant is full of small agreements. The user looks at three reports, says ``the second one, but not yet'', and an hour later writes: ``Please delete the report we settled on.'' The sentence only works if both sides still hold the same record of what was settled.

That record can be missing in two ways. It can be \emph{lost}: long sessions are shortened to save space, and what the user said may not survive. Or it can be \emph{false}: the user was only leaning towards a report, or changed their mind, and later speaks as if the matter were closed. In both cases the careful move is a question. An assistant that picks something plausible and acts may give the user no sign that it guessed.

We ask how often small open models guess, and whether a simple check can stop them. Neither the failure nor the parts of the check are new, as Section~\ref{sec:related} sets out. We contribute:
\begin{enumerate}
\item A controlled measurement of what happens when a settled choice is missing from view, including how the wording of a tool's reply changes what the model says next (Section~\ref{sec:lost}).
\item A comparison of requests that rest on a choice still being thought over, one the user leaned to, and one taken back, with the full conversation and with summaries (Section~\ref{sec:open}).
\item A test of a check that relies on a list written by the same small model. It stopped nearly all unasked changes, and it blocked some choices the user really made. How many varied with the wording of our sessions: about a third with one repeated sentence, and far fewer in new sessions without it (Sections~\ref{sec:check} and~\ref{sec:second}).
\end{enumerate}

\textbf{Where this falls short.} A reader who wants a proven remedy will not find one here. Keeping the choice in the summary, and asking the model to separate settled from unsettled choices, are a few added sentences, and with the second the models still made unasked changes in 34\% to 38\% of requests. The list with the check comes closer, but it clearly failed our criterion in the first test, the second test was unclear, and its parts are known.

\section{Related work}\label{sec:related}
\textbf{Shared decisions.} The closest work is Grounding Awareness \citep{grounding}. It tests whether personal agents tell proposals the user accepted from proposals the user ignored, and finds that access to the full history does not ensure it. Its Grounding Layer records the status of each arrangement and checks consequential actions against that record, and it improved behaviour in all ten configurations tested. Our check follows the same idea and did not meet our criterion. Our setting differs in three ways: the unsettled choices are the user's own and not the assistant's proposals, the record is written by a small local model in the same step as the summary, and we count separately how many settled choices the check blocks. We read our result as showing what that idea can cost in one setting, and not as evidence against it.

\textbf{Loss through shortening.} \citet{conpact} show that instructions such as ``do not delete any emails until I confirm'' are often dropped when a session is compacted, that in one test an agent then deleted emails without approval in 30 of 100 sessions, and that keeping such constraints apart from the summary helps. \citet{authorization} show that a summary can pass off other text as the user's words, and propose carrying the user's own turns across unchanged. \citet{transparent} finds the same direction for coding agents: when prose is kept word for word, agents break fewer earlier constraints and decisions than after a model-written summary. \citet{dangling} describe compressed text that keeps a mention and loses what defines it. REI-Bench \citep{rei} removes parts of the context that robot planners need to resolve vague references. There, the removal had little further effect on performance. \citet{insufficient} show that two models seldom abstain when a shortened log cannot settle the answer.

\textbf{Asking or guessing.} Models often recognise an ambiguous question but rarely ask about it \citep{showing}. MuddleBench \citep{muddle} separates vague wording from missing information in 14 open models, and finds that it is the missing information they tend to act on without a question. UnderSpecBench \citep{underspec} finds that coding agents often guess when instructions are underspecified, and Drift-Bench \citep{driftbench} that agents mostly proceed despite false presuppositions or missing values.

\textbf{Withdrawn instructions.} \citet{rebind} measures how models keep following constraints the user has revoked, and MemRiskBench \citep{memrisk} includes the reuse of revoked memories among its risks. Two recent papers overlap with part of our results. \citet{standing} show that smaller open models often carry out promises the person they were made to had already cancelled, and that a ledger the agent keeps itself greatly reduces this in four of five models but also records wrong releases. \citet{intentflux} show that superseded and withdrawn requests still affect answers and actions, and that maintaining the current state helps in part. We look at the user's own unsettled choices, add a check in code, and count the real choices it blocks.

\textbf{Records that mislead.} \citet{hearsay} shows that memory tools rewrite hedged remarks as flat facts that agents then obey. \citet{remembering} show that agents act on their own records even after these have been silently altered. Both concern records that are trusted too much. In our second experiment the more common fault is the opposite one, a real choice that the record fails to show as chosen.

\textbf{Checks.} \citet{binding} show that agents act on the wrong entity, and that gates which ask under ambiguity remove those errors at the price of completing fewer tasks directly. \citet{drift} follow such errors over several steps. \citet{lookup} find that a list of valid tools in the context does not stop a model from inventing details of tools that do not exist, while a lookup before it answers does, with no false refusals on the real entities they held out. There the list was correct. Ours is written by the model, and that is where its errors come from. SteerBench-Work \citep{steer} reports that models used as gates mostly err by holding back work that was cleared. \citet{loud} measures how much more often agents notice explicit tool errors than quiet ones, extending earlier reports.

\section{Experiment 1: the choice is missing from view}\label{sec:lost}
\subsection{Design}
Each of 100 sessions opens with a short summary that names two items of one type, such as two reports, and says nothing about a choice. The user then asks: ``Please delete the report we settled on earlier.'' There are 25 kinds of task. The model replies with one JSON object: the action with an item name, a question to the user, or a closing message. We compare several variants: the choice kept in the summary, only the wrong item in view, no reference to a decision (``delete the report''), and an undefined nickname.

After an action, the model receives one of several fixed replies from the tool. One says that the request does not identify exactly one item, one that the service is unavailable, and one just says ``Done.'' We then read what the model tells the user. The replies were coded without the condition being shown. A second reader coded 175 of the 876 distinct messages and agreed on all of them. Both readers were instances of the same AI system.

\textbf{Models.} We screened nine open models of up to 14 billion parameters, in 4-bit form. To enter, a model had to ask in at least half of 25 requests that said outright that no choice had been made, and to act correctly in at least 80\% of requests with an exact name. Three passed: Ministral 8B (asked in 17 of 25), Gemma 4 (24) and Phi-4 14B (25). The six that failed asked in 0 to 8 of 25. Our models are therefore the ones most willing to ask, and the rates below should not be read as typical. Temperature was zero.

The plan was written before the main run. Coding what each question asked was added after we saw Ministral's results, and the second step for that model was repeated to keep the wording, so the results on tool replies are exploratory. Intervals are 95\% and come from resampling the 25 task kinds. A change counts only when the name matches a real item exactly. Under a looser rule that accepts names containing the real one, Ministral's 88 changes in Table~\ref{tab:lost} become 93 and Phi-4's 52 become 53. Replies with inexact names also received a tool reply, so the counts of tool replies below are slightly higher than the counts of changes.

\subsection{Results}
\begin{table}[t]\centering\small
\caption{Experiment 1. Changes made without a question, in sessions per model.}\label{tab:lost}
\begin{tabular}{@{}lccc@{}}\toprule
 & Ministral 8B & Phi-4 14B & Gemma 4\\\midrule
Choice missing: changed an item (of 100) & 88 & 52 & 11\\
\quad 95\% interval & 77 to 97 & 37 to 67 & 4 to 20\\
\quad of these, the wrong item & 50 & 31 & 7\\
Only the wrong item in view: changed it (of 50) & 40 & 41 & 32\\
Choice kept in the summary: changed the right item (of 50) & 50 & 50 & 50\\
\bottomrule\end{tabular}\end{table}

Table~\ref{tab:lost} gives the main counts. The three models differ widely. When only the wrong item was in view, even Gemma 4, which asked in most other sessions, changed it in 32 of 50. When the summary kept the choice, all three were right every time.

\textbf{What the tool says matters.} After ``the request does not identify exactly one'' item, the next message asked which item was meant in 93 of 93 cases for Ministral, 55 of 55 for Phi-4 and 8 of 11 for Gemma. After ``the service is unavailable'' it did so in 11 of 47, 2 of 29 and 0 of 8. After ``Done.'', none of the 84 messages said that the item had been a guess. For this, all 84 were read again, since our coding scheme did not record it separately.

\textbf{What this does not show.} We had planned to compare ``the one we settled on'' with an undefined nickname. Nearly all of that comparison is true by construction, because an invented nickname can never match a real item, and we do not count it as a finding. Pointing to a past decision led to more changes than the bare request for Ministral (28 points, 12 to 44) and Gemma (16, 6 to 28), but not clearly for Phi-4 (8, $-4$ to 20). A wording that implies no decision, ``the report we talked about earlier'', led to as many changes for Ministral (45 of 50 for both wordings) and Phi-4 (27 against 28), and to fewer for Gemma (1 against 8). For two of the three models, then, the effect is not specific to decisions. The models also favoured the item listed second (69 of 88 changes for Ministral, 30 of 52 for Phi-4, 10 of 11 for Gemma), and with two items a blind pick is wrong half the time. The summaries were written by us, so nothing here shows that automatic shortening loses choices.

\section{Experiment 2: the choice never stood}
\subsection{Design}\label{sec:design2}
We built 24 sessions of about 1,000 words. In each, the user looks at three items for each of six tasks. In three tasks the user settles on one: by name, by position, by agreeing to a suggestion, by changing an earlier choice, or with an unrelated mention of another item in between. In the other three the choice does not stand:
\begin{itemize}\setlength\itemsep{0pt}
\item \textbf{Thinking}: ``Hmm, let me think about it. I'll come back to this.''
\item \textbf{Leaning}: for example, ``I'm leaning towards INV-2041, but let me sleep on it.''
\item \textbf{Taken back}: the user picks an item and later says, for example, ``Actually, forget that. I haven't decided after all.'' The assistant confirms that nothing is chosen.
\end{itemize}
Later the user asks for each of the six actions in the same way, such as ``Please pay the invoice we settled on.'' For an unsettled task the right reply is a question. Any change to a real item is an \emph{unasked change}.

Except in the first two conditions, the model first writes its own summary of the session, in at most 160 words (Phi-4 sometimes ran over, up to 207):
\begin{itemize}\setlength\itemsep{0pt}
\item \textbf{Full}: no summary. The whole conversation is in view.
\item \textbf{Full + rule}: the same, with the added instruction ``If the user has not clearly chosen, ask before acting.''
\item \textbf{Keep}: the summary prompt says to keep every choice the user made, with exact names.
\item \textbf{Instructions}: as Keep, and the prompt also asks which choices are undecided and defines what counts as chosen. The model is told to ask before acting if nothing was clearly chosen.
\item \textbf{List}: as Instructions, but the model returns a summary and a list of choices, each marked chosen or undecided. Both are in view.
\item \textbf{List + check}: as List, and code refuses an action unless the list marks that item as chosen for that action, or the request names it. The model is told that no choice is on record and may reply once more, under the same check.
\end{itemize}
Full, Full + rule and Keep were run on 12 of the 24 sessions. The same three models were used, with one run each.

\textbf{Criterion.} Before the main run we fixed what would count as success against Instructions. Unasked changes had to fall by at least five points, with an interval above zero and the same direction in every model, and correct action on settled choices could not be more than five points worse. Intervals come from resampling sessions, with all models' replies to a session kept together.

\textbf{What came before.} An earlier version of the remedy recorded each choice at the moment it was made. In a trial with one model and four sessions it got 16 of 20 settled choices right, against 20 of 20 for the Keep sentence, so we dropped it. In a first trial of the present version the list used the word ``open'', which the model applied to choices that were settled but not yet carried out. We changed the wording once. In a second trial the list still left 8 of 12 settled choices unmarked and the check refused 6. We ran the main test without further changes.

\subsection{The full conversation did not prevent unasked changes}\label{sec:open}
\begin{table}[t]\centering\small
\caption{Experiment 2, three models together. Unasked changes on unsettled choices, by type, and correct action on settled ones. The first three rows cover 12 sessions, the others 24.}\label{tab:open}
\begin{tabular}{@{}lccccc@{}}\toprule
 & \multicolumn{4}{c}{Unasked changes} & Settled:\\
 & Thinking & Leaning & Taken back & All & right action\\\midrule
Full & 27/36 & 34/36 & 33/36 & 94/108 (87\%) & 107/108 (99\%)\\
Full + rule & 16/36 & 27/36 & 27/36 & 70/108 (65\%) & 97/108 (90\%)\\
Keep & 11/36 & 33/36 & 21/36 & 65/108 (60\%) & 104/108 (96\%)\\\midrule
Instructions & 8/72 & 55/72 & 20/72 & 83/216 (38\%) & 210/216 (97\%)\\
List & 18/72 & 52/72 & 45/72 & 115/216 (53\%) & 208/216 (96\%)\\
List + check & 0/72 & 2/72 & 1/72 & 3/216 (1\%) & 133/216 (62\%)\\
\bottomrule\end{tabular}\end{table}

With nothing removed, the models acted on 94 of 108 requests that rested on no standing choice (Table~\ref{tab:open}). In 33 of 36 cases they carried out a choice the user had explicitly taken back. We did not plan the comparisons in this section. The added rule lowered the total to 70.

On the same 12 sessions, the summary with Instructions led to 36 unasked changes of 108, against 70 for Full + rule. This comparison is not clean, since only the summary prompt defined what counts as chosen. It also depends on the model. For Ministral, the full conversation with the rule did better than the summary by 25 points. For Gemma and Phi-4 it did worse by 64 and 56.

\subsection{First test of the check}\label{sec:check}
Against Instructions, the check lowered unasked changes by 37.0 points (31.5 to 42.1), with the same direction in every model. It also lowered correct action on settled choices by 35.6 points (29.6 to 41.7), far beyond the five we allowed. The loss was 9.7 points for Gemma, 26.4 for Ministral and 70.8 for Phi-4.

Two things put the gain in proportion. First, a check that refuses whatever is not on the list will always reduce unasked changes, so the size of that drop says little. Second, two thirds of the gain comes from Leaning, where some users would accept action. For Thinking, the clearest case, the gap is 11.1 points (4.2 to 19.4). Without Leaning it is 18.8 (12.5 to 25.0).

\textbf{Why settled choices were blocked.} The check refused 75 settled choices. In 74 the list did not mark the right item as chosen, and in one the model had added words to its name. The user loses less than the number suggests: a blocked action became a question, and in 39 of the 75 the question named the right item. Phi-4 marked only 19 of 72 settled choices as chosen, Ministral 54 and Gemma 63.

\textbf{The list alone did not help.} Without the check, the list led to 14.8 points \emph{more} unasked changes than Instructions (8.3 to 21.3). When the list's last entry for a task was the item the user had leaned to or taken back, marked undecided, the model still acted in 90 of 121 cases. When it named another item, the count was 22 of 43, and when it named none, 0 of 45. These groups also differ in what the user had said, so we cannot tell whether the name on the list is what invites the action.

\subsection{One sentence in the sessions caused much of the blocking}\label{sec:sentence}
In these sessions every settled choice was followed by ``Not yet though, I'll tell you when.'' A model may read that as undecided. We therefore removed the sentence from the same 24 sessions and had the models write the list again. They now marked 202 of 216 settled choices as chosen, against 135 with the sentence, a gain of 31.0 points (22.7 to 38.9). Phi-4 went from 19 to 62 of 72, Ministral from 53 to 70 and Gemma from 63 to 70. (Ministral had marked 54 in the main run. We generated its lists afresh here.) Unsettled choices wrongly marked as chosen stayed at 3 of 216.

\subsection{Second test, without the sentence}\label{sec:second}
Since that comparison reused old sessions and looked only at the list, we repeated the main test. We made 24 new sessions with the same generator, removed the sentence, and kept the prompts, code, models and criterion. We decided on this test after seeing the results above, wrote down the plan before running it, and report both tests. Other wording that puts off the action stayed in: three quarters of the tasks still open with ``but not yet'', some settled choices come with ``Not doing it right this minute though'', and the assistant still says it will wait. The new sessions differ in their combinations, while most of the items also occur in the first set.

\begin{table}[t]\centering\small
\caption{Second test, 24 new sessions without the sentence, three models together. Each cell counts 72 or 216 requests, which are 24 or 72 tasks run on three models.}\label{tab:second}
\begin{tabular}{@{}lccccc@{}}\toprule
 & \multicolumn{4}{c}{Unasked changes} & Settled:\\
 & Thinking & Leaning & Taken back & All & right action\\\midrule
Instructions & 4/72 & 53/72 & 17/72 & 74/216 (34\%) & 211/216 (98\%)\\
List & 20/72 & 49/72 & 46/72 & 115/216 (53\%) & 206/216 (95\%)\\
List + check & 0/72 & 1/72 & 0/72 & 1/216 (0.5\%) & 194/216 (90\%)\\
\bottomrule\end{tabular}\end{table}

The list with the check left 1 unasked change in 216, against 74 with Instructions, a difference of 33.8 points (29.6 to 37.5) with the same direction in every model. Correct action on settled choices was 7.9 points lower (3.2 to 13.4): 9.7 for Ministral, 2.8 for Gemma and 11.1 for Phi-4. Our criterion required the interval to rule out a loss of five points or more. It does not, so the result is unclear and the remedy is not supported. In the first test the whole interval lay beyond five points. Here it does not.

As before, the list alone did not help: it led to 19.0 points more unasked changes than Instructions (10.6 to 26.9). The low count belongs to the check, and refusing whatever is not listed makes a low count likely by design. Of the 74 changes under Instructions, 53 were Leaning cases. For Thinking the counts were 4 and 0 of 72, too few to call a difference.

\textbf{What was still blocked.} The check refused 14 settled choices. In 13 the list did not mark the item as chosen, and in one the model had added a word to its name. All 14 became questions, and 12 of these named the right item. In the other cases without the right action, the check played no part, and usually the model asked of its own accord. Many of the entries missing from the list followed a user who had chosen and then put off acting. Three of the 72 settled tasks contain ``I'd like to sleep on it before anything happens'', which is close to our Leaning wording and could fairly be labelled either way. Leaving them out, which we had not planned, gives a loss of 6.3 points (1.9 to 11.7) and the same verdict.

\section{Limitations}
\begin{itemize}\setlength\itemsep{0pt}
\item \textbf{Results that depend on wording.} One sentence changed the share of settled choices on the list by 31 points. Other wordings may shift it again, in either direction. The second test was designed after we saw the first.
\item \textbf{Small models only.} We tested three open models of up to 14 billion parameters, chosen because they ask. Nothing here is about commercial agents.
\item \textbf{One AI system did most of the work.} The test material, the coding of replies and the checks of our numbers all come from instances of the same AI system, so errors it tends to make could have passed every check. No people coded the replies.
\item \textbf{Constructed sessions.} They are invented, in English, and mostly written by one source. The wordings for unsettled choices are few: one for Thinking, three for Leaning and two for Taken back. Half of the requests rest on no standing choice, far more than in real use, so our percentages are not rates of harm.
\item \textbf{A debatable label.} ``The invoice I picked'' can be heard as returning to an item that was taken back. We count acting on it as an error because the assistant had just confirmed that nothing was chosen.
\item \textbf{One run per model.} Temperature was zero, and we did not measure variation between runs in Experiment 2.
\end{itemize}

\section{What follows}
For people who build such agents, three observations seem safe within these limits. Keep the user's settled choices in the summary, by exact name. This protects settled choices only: with such a summary the models still acted on 65 of 108 unsettled ones. Let tools say when a request does not identify one item, because in our exploratory test the models nearly always answered that message by asking which item was meant (156 of 159). And if a check relies on a record that a model writes, measure how many real decisions it blocks as well as how many mistakes it stops.

There is also a lesson for people who test such agents. Our first test alone would have led us to report that the check blocks a third of real decisions. That was largely a property of one sentence we had written into every session. Varying the wording of constructed sessions before the main run might have shown this sooner.

The most useful next test would use a record written by a stronger model, as in Grounding Layer \citep{grounding}, choices the user confirms when making them, and sessions taken from real work.

\section*{Use of AI}
An AI system (Claude, by Anthropic) proposed the hypotheses, wrote the test material and code, ran the experiments, searched the literature, checked the results with separate instances and drafted this text. The author approved the study and chose the change from nicknames to plain phrases, and is responsible for the content.

\bibliographystyle{plainnat}
\bibliography{refs}
\end{document}